\documentclass[letterpaper]{article} 
\usepackage[preprint]{aaai2027}
\usepackage[hyphens]{url} 
\usepackage{graphicx} 
\usepackage{natbib} 
\usepackage{caption} 
\usepackage{amsmath,amssymb,amsthm,bm}
\usepackage{booktabs}
\usepackage{multirow}

\newtheorem{theorem}{Theorem}
\newtheorem{proposition}{Proposition}

\theoremstyle{definition}
\newtheorem{assumption}{Assumption}

\theoremstyle{remark}

\newcommand{\ignore}[1]{}

\newcommand{\var}{\mathrm{var}}

\newcommand{\cov}{\mathrm{cov}}

\title{Trajectory-Level Physics-Informed Uncertainty Quantification}
\author{
    Yu Zhang\textsuperscript{\rm 1},
    Liuhua Peng\textsuperscript{\rm 2}\corresponding,
    Changliang Zou\textsuperscript{\rm 1}
}
\affiliations{
    \textsuperscript{\rm 1}School of Statistics and Data Science,
    LEBPS, LPMC and KLMDASR, Nankai University\\
    \textsuperscript{\rm 2}School of Mathematics and Statistics,
    University of Melbourne\\
    yu.zhang@mail.nankai.edu.cn, liuhua.peng@unimelb.edu.au, zoucl@nankai.edu.cn
}

\begin{document}
\raggedbottom
\maketitle

\begin{abstract}
Neural operators predict solution fields for new physical inputs but do not by themselves quantify predictive uncertainty. We consider settings in which each input is observed at a finite, input-dependent set of queried locations, with possibly dependent responses. Our goal is to construct prediction intervals that control the expected trajectory-level average miscoverage rate over the queried locations of a new trajectory. We learn a positive error scale from training trajectories using queried locations and physics residuals, and calibrate either a shared or input-dependent threshold to formulate the prediction intervals. The physics-informed residuals provide input-specific information beyond location and help capture local coverage variation. Under trajectory exchangeability, we establish finite-sample control of expected trajectory-level miscoverage for a shared threshold and weighted risk bounds for input-dependent thresholds. We also characterize when physics-informed scaling reduces variation in local coverage. Experiments on two simulated PDEs, composite thermography, and electromagnetic scattering show that physics residuals can improve coverage stability while maintaining target mean coverage.
\end{abstract}

\section{Introduction}

Many scientific tasks require solutions to partial differential equations (PDEs) or other physics-based models. Neural operators, including DeepONet \citep{lu2021learning} and the Fourier neural operator \citep{li2021fourier}, learn mappings from physical inputs to the corresponding solution fields. Across problem instances, these inputs may differ through coefficients, forcing terms, or initial and boundary conditions. Physics-informed variants further incorporate the governing equations and physical conditions into model training \citep{wang2021learning,li2024physics}. Despite these advances, their prediction errors may vary across physical inputs and queried locations, while neither the training loss nor a physics residual alone quantifies predictive uncertainty. Reliable use of neural operators therefore requires uncertainty quantification for new physical inputs and queried locations.

Bayesian approximations, ensembles, and generative operator models estimate predictive distributions \citep{garg2022variational,yang2022scalable,garg2023randomized,magnani2022approximate,bulte2025probabilistic}, but their coverage depends on model assumptions. Conformal methods provide distribution-free alternatives under
exchangeability, including marginal coverage for randomly sampled
input--location pairs and simultaneous coverage over prescribed grids or
entire solution fields
\citep{ma2024calibrated,garg2025neuroscience,kobayashi2025cmco,moya2025conformalized}.

In many applications, however, the response for each physical input is observed only at a finite, sparse set of queried locations. Both the query count and the queried locations may depend on the input, and responses within the same input may be dependent. We refer to the physical input together with its queried locations and responses as a trajectory. This setting is not directly addressed by guarantees for a single randomly sampled query or by methods requiring simultaneous coverage over a fixed grid or the full field. A natural target is therefore the expected average miscoverage over the queried locations of a new trajectory.

\begin{figure}[t]
    \centering
    \includegraphics[width=\columnwidth]
    {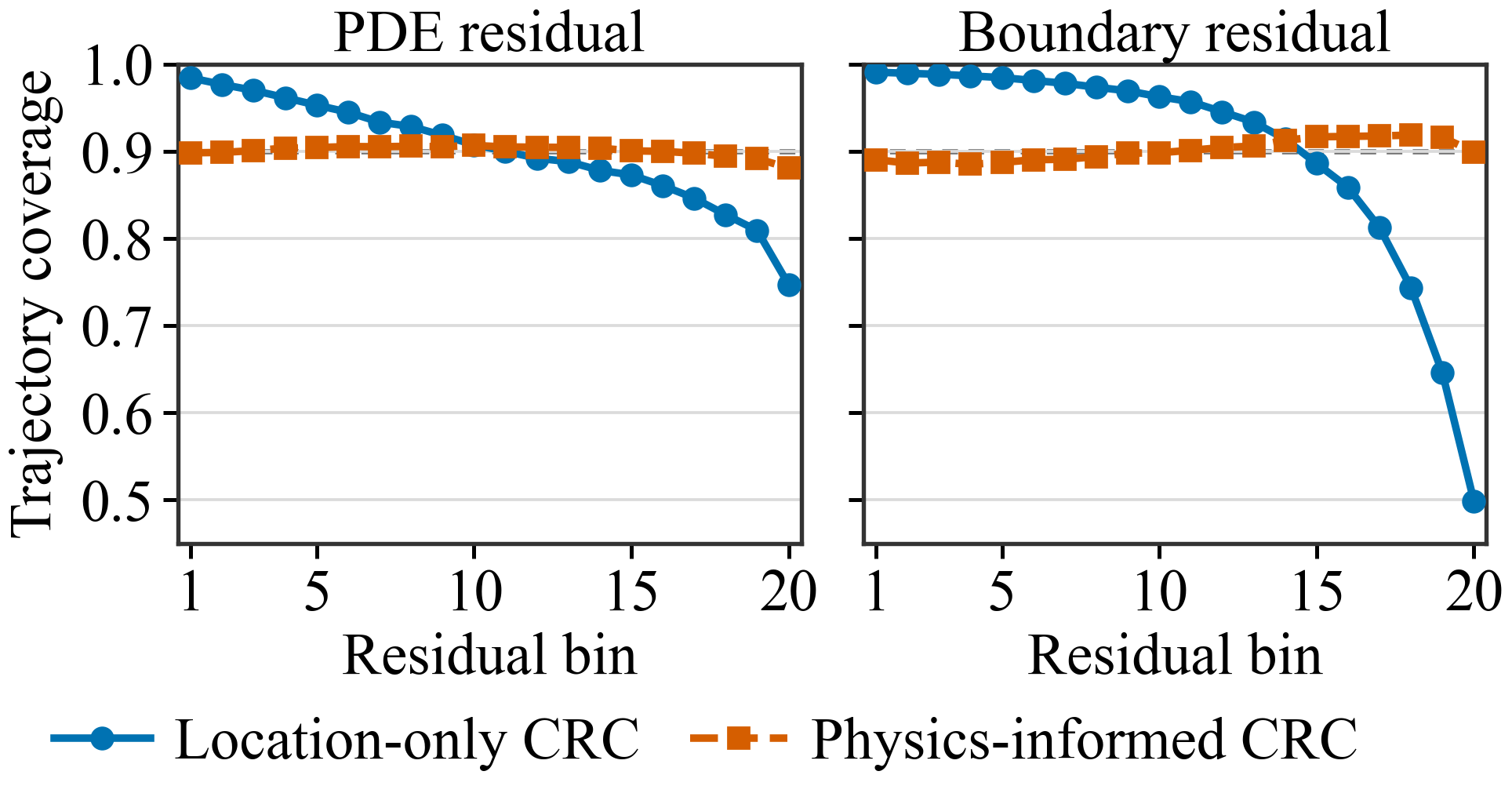}
    \caption{Trajectory coverage across PDE- and boundary-residual bins in the Wave experiment. The dashed line marks $1-\alpha=0.90$.}
    \label{fig:wave-residual-coverage}
\end{figure}

Even when the trajectory-level target is attained, coverage may still vary across inputs and queried locations. A location-only scale assigns the same scale to all physical inputs queried at the same location and therefore cannot capture input-specific variation in prediction-error magnitude. Figure~\ref{fig:wave-residual-coverage} shows substantial coverage differences across PDE- and boundary-residual groups, with pronounced undercoverage for the location-only scale in several high-residual groups. By comparison, the physics-informed scale yields more stable coverage across these groups. This motivates incorporating physics residuals into the scale model. Since these residuals measure violations of the governing equation and its conditions rather than prediction error itself, their association with error magnitude is learned from labeled trajectories.

Motivated by this residual-dependent variation, we construct prediction intervals in two stages. The training trajectories are used to fit the neural operator and the scale model, while a separate calibration sample determines the conformal threshold. 
We consider a location-only scale, which captures systematic variation across queried locations, with a physics-informed scale that additionally uses governing-equation and physical-condition residuals to capture variation in error magnitude across both inputs and locations.

The calibration threshold is obtained either as a single value shared across physical inputs using conformal risk control \citep[CRC]{angelopoulos2024conformal}, or as an input-dependent function using AA-CRC \citep{blot2025automatically}.
The shared threshold targets the overall trajectory-level risk, whereas the input-dependent threshold accounts for variation in conditional trajectory risk that remains after scaling. Thus, the scale and threshold address complementary sources of heterogeneity: the former adjusts interval widths across queried locations, and the latter permits further adaptation across physical inputs. 

Under trajectory exchangeability, we establish finite-sample control of expected trajectory-level miscoverage for the shared-threshold procedure without requiring independence among responses within a trajectory. For input-dependent thresholds, we derive weighted risk bounds under reweighted input distributions. These  guarantees hold regardless of whether the scale model is correctly specified.
We also study how the scale function affects variation in local coverage. Our analysis shows that physics-informed scaling can improve coverage stability when the residual features help the scale better reflect changes in prediction-error magnitude across queried locations.


The contributions of this paper are:
\begin{itemize}
\item We formulate uncertainty quantification for finite, input-dependent query sets using a trajectory-level miscoverage loss that allows arbitrary dependence among responses within a trajectory.
\item We construct prediction intervals using location and physics residuals to model variation in prediction-error magnitude, together with either a shared or input-dependent calibration threshold.
\item We characterize how the choice of scale affects coverage stability
across queried locations at the same average coverage for each input.
\item We evaluate the framework on two simulated PDEs and two real data sets, comparing location-only and physics-informed scales under shared and input-dependent thresholds. Physics-informed scaling substantially reduces coverage variation and interval length in the simulations, with more modest gains in the measured data, while maintaining near-nominal mean trajectory coverage.
\end{itemize}

\subsection{Related Work}

Uncertainty quantification for neural operators has been studied through Bayesian approximations, randomized priors, ensembles, and conditional generative models \citep{garg2022variational,yang2022scalable,garg2023randomized,magnani2022approximate,bulte2025probabilistic}. Conformal approaches provide distribution-free alternatives, including function-valued regions, gridwise bands, domain-level guarantees, and prediction intervals for randomly sampled input--location pairs \citep{ma2024calibrated,garg2025neuroscience,kobayashi2025cmco,moya2025conformalized}. Locally adaptive methods have also been developed under local exchangeability \citep{harris2025locally}. These methods do not directly address trajectories with finite, input-dependent query sets and dependent responses within each physical input.

Physics-informed neural operators incorporate residuals of the governing PDE and its initial and boundary conditions during training \citep{wang2021learning,li2024physics}. Recent conformal methods use physics residuals directly as nonconformity scores for full-field uncertainty quantification or calibrate prediction errors from physics-informed neural networks using labeled data \citep{podina2024conformalized,gopakumar2025calibrated,yu2026conformal}. In contrast, we use locations and physics residuals as predictors of error magnitude, estimate the scale from training trajectories, and calibrate prediction intervals on a separate sample. The resulting problem is formulated at the trajectory level and is addressed using CRC and AA-CRC \citep{angelopoulos2024conformal,blot2025automatically}. Related function-class methods provide conditional or weighted risk guarantees \citep{gibbs2025conformal}. Our setting is also connected to conformal inference for functional and hierarchical data \citep{diquigiovanni2025importance,wang2026registration,lee2023hierarchical}, but targets expected coverage over a finite, input-dependent query set rather than simultaneous coverage of an entire function or reconstruction of an unobserved segment.

\section{Problem Setup}
\label{sec:problem-setting}

Let $X\in\mathcal X$ denote the physical input to the system, such as a coefficient field, forcing term, or initial and boundary data. The corresponding solution field $u_X$ satisfies, schematically,
\begin{align*}
    \mathcal L_Xu_X(z)=0,\qquad \mathcal B_Xu_X(z)=0,
\end{align*}
where $\mathcal L_X$ is the governing differential operator and $\mathcal B_X$ collects the relevant initial, boundary, and other physical conditions. For a queried location $z$, let $Y(X,z)$ denote the response to be predicted. In a noiseless simulation, $Y(X,z)=u_X(z)$; in an experiment, the response may contain measurement noise or unresolved physical variation.

For physical input $X_i$, the labeled observations form a trajectory
\begin{align*}
    O_i&=(X_i,M_i,\mathcal D_i), \  \mathcal D_i&=\bigl\{(Z_{ij},Y_{ij}):j=1,\ldots,M_i\bigr\},
\end{align*}
where $Y_{ij}=Y(X_i,Z_{ij})$ is the response at the $j$th queried location. The query count $M_i$ and the queried locations $Z_{ij}$ may depend on $X_i$ and may differ across trajectories. Thus, trajectories need not share a common query grid or contain the same number of observations.

The available labeled trajectories are divided into disjoint training and calibration samples. The training sample is used to fit the neural operator and the error-scale models. The calibration sample is used to select the conformal threshold and thereby construct the prediction intervals. We denote the calibration trajectories by $O_1,\ldots,O_n$. 

The fitted neural operator provides the point prediction $\widehat\mu(X,z)$, which is treated as fixed throughout. It also allows the governing-equation and physical-condition residuals to be evaluated without observing the response at the queried location:
$R_{\mathcal L}(X,z)=\mathcal L_X\widehat\mu(X,z)$ and $
\boldsymbol R_{\mathcal B}(X)=\mathcal B_X\widehat\mu(X,\cdot)$.
Here, $\boldsymbol R_{\mathcal B}(X)$ is a finite-dimensional summary of the initial-, boundary-, or other condition residuals used in a given application. We collect the available residual information as
\begin{align*}
    \boldsymbol R(X,z)=\bigl(R_{\mathcal L}(X,z),\boldsymbol R_{\mathcal B}(X)\bigr).
\end{align*}
These residuals are not assumed to equal the prediction error. Rather, the training sample is used to learn their association with the magnitude of the prediction error.

\paragraph{Target trajectory and trajectory-level risk.}
Consider a new target trajectory
\begin{align*}
    O_{n+1}&=(X_{n+1},M_{n+1},\mathcal D_{n+1}),\\
    \mathcal D_{n+1}&=\bigl\{(Z_{n+1,j},Y_{n+1,j}):j=1,\ldots,M_{n+1}\bigr\}.
\end{align*}
At prediction time, the physical input $X_{n+1}$, the query count $M_{n+1}$, the queried locations $Z_{n+1,j}$, and the residual features $\boldsymbol R(X_{n+1},Z_{n+1,j})$ are available, whereas the responses $Y_{n+1,j}$ are unobserved.

Fix a target miscoverage level $\alpha\in(0,1)$. For any prediction interval $C(\cdot,\cdot)$, define its trajectory-level miscoverage loss by
\begin{align*}
    L_{n+1}(C)=\frac{1}{M_{n+1}}\sum_{j=1}^{M_{n+1}}\mathbf 1\left\{Y_{n+1,j}\notin C(X_{n+1},Z_{n+1,j})\right\}.
\end{align*}
Our goal is to construct an interval-valued prediction rule $\widehat C$ that assigns an interval $\widehat C(x,z)$ to the response at any physical input $x$ and queried location $z$, and satisfies
\begin{align}
    \mathbb E\left\{L_{n+1}(\widehat C)\right\}\leq\alpha.
    \label{eq:trajectory-risk-target}
\end{align}
Equivalently, the expected average coverage of $\widehat C$ over the queried locations of a new trajectory is at least $1-\alpha$: 
\begin{equation}
    \notag 
    \begin{aligned}
        & \mathbb E\left[M_{n+1}^{-1}\sum_{j=1}^{M_{n+1}}\mathbf 1\left\{Y_{n+1,j}\in\widehat C(X_{n+1},Z_{n+1,j})\right\}\right] \\
        & \quad \geq 1-\alpha.
    \end{aligned}
\end{equation}
The expected trajectory-level miscoverage equals the probability of
miscoverage when we first draw a new trajectory and then select one of
its observed queries uniformly at random. Because the loss is averaged within each trajectory before taking the outer expectation, every physical input receives equal weight, irrespective of its query count. The guarantee applies to a new trajectory generated under the same joint input and query mechanism as the calibration trajectories. It is neither simultaneous coverage of the entire solution field nor a guarantee for an arbitrarily selected query set.

\paragraph{Conditional trajectory risk and local coverage.}
Even if the marginal target in \eqref{eq:trajectory-risk-target} is satisfied, the trajectory risk may vary across physical inputs. For a prediction rule $C$, define the conditional trajectory risk by
\begin{align*}
    r_C(x)=\mathbb E\left\{L_{n+1}(C)\mid X_{n+1}=x\right\}.
\end{align*}
By the law of iterated expectation, $\mathbb E\left\{L_{n+1}(\widehat C)\right\}
=\mathbb E\left\{r_{\widehat C}(X_{n+1})\right\}$.
Thus, the marginal guarantee does not imply that
$r_{\widehat C}(x)\leq\alpha$ for every $x$.

To describe variation across queried locations, conditionally on the target trajectory, draw
$J\sim\operatorname{Unif}\{1,\ldots,M_{n+1}\}$ and set $(Z,Y)=(Z_{n+1,J},Y_{n+1,J})$. Define the local coverage probability
\begin{align*}
    p_C(x,z)=\mathbb P\left\{Y\in C(x,z)\mid X_{n+1}=x,Z=z\right\}.
\end{align*}
By construction, $r_C(x)=1-\mathbb E\left\{p_C(x,Z)\mid X_{n+1}=x\right\}$.
Thus, the trajectory-level target controls coverage after averaging first over the queried locations within each physical input and then over the distribution of physical inputs. It does not directly control how $p_C(x,z)$ varies across inputs and locations.
This motivates prediction intervals that combine a scale based on location and physics residuals with a calibrated threshold. The scale captures predictable variation in error magnitude across queried locations, while the threshold controls trajectory-level risk and may depend on $X$ to account for remaining variation across physical inputs. Our aim is to reduce variation in $p_C(x,z)$ without sacrificing the trajectory-level guarantee.

\begin{assumption}[Trajectory Exchangeability]
\label{ass:exchangeability-fixed}
    Conditional on the training sample, the calibration trajectories $O_1,\ldots,O_n$ and the target trajectory $O_{n+1}$ are exchangeable. 
\end{assumption}

Assumption~\ref{ass:exchangeability-fixed} is imposed at the trajectory level rather than on individual input--location pairs. It allows both the query count and queried locations to depend on the physical input and requires no independence or exchangeability among observations from the same trajectory.

\section{Physics-Informed Prediction Intervals}
\label{sec:method}

We construct prediction intervals by combining a fitted error scale with a threshold selected from the calibration trajectories. For $k\in\{0,1\}$, let $\widehat s_k(x,z)>0$ denote one of the two scale models defined below, and define
\begin{align}
    \widehat C_{k,q}(x,z)&=\{y:S_k(x,z,y)\leq q(x)\},\label{eq:prediction-set}
\end{align}
where $S_k(x,z,y)=|y-\widehat\mu(x,z)|/\widehat s_k(x,z)$, and $q:\mathcal X\to\mathbb R$ is a threshold function. When $q(x)\geq0$, $\widehat C_{k,q}(x,z)$ is centered at $\widehat\mu(x,z)$ with width $2q(x)\widehat s_k(x,z)$. For a fixed physical input $x$, the threshold is shared across its queried locations, while the scale allows the interval width to vary with $z$. We consider both a threshold shared across physical inputs and a threshold that depends on $x$.

\subsection{Error Scales and Trajectory Loss}
\label{sec:scale-models}

Let $(X,M,\mathcal D)$ denote a generic trajectory, and let $(Z,Y)$ be obtained by selecting one of its $M$ queried response--location pairs uniformly, as defined in Section~\ref{sec:problem-setting}. We consider the population scales
\begin{align*}
    s_0^2(z)
    &= \mathbb E\bigl[\{Y-\widehat\mu(X,Z)\}^2 \mid Z=z\bigr],\\
    s_1^2(x,z)
    &= \mathbb E\bigl[\{Y-\widehat\mu(X,Z)\}^2 \mid Z=z,\\
    &\qquad \boldsymbol R(X,Z)=\boldsymbol R(x,z)\bigr].
\end{align*}
The location-only scale $s_0$ describes variation in prediction-error magnitude associated with the queried location. The physics-informed scale $s_1$ additionally conditions on the residual vector and can therefore capture variation across physical inputs queried at the same location.

The fitted scales $\widehat s_0(z)$ and $\widehat s_1(x,z)$ are estimated from the training trajectories or an independent set of trajectories, with $\widehat s_0(x,z)\equiv\widehat s_0(z)$. 
The residuals enter $\widehat s_1$ as predictors of error magnitude rather than as prediction errors themselves; their relationship with the observed errors is learned from the training sample. The conditional root-mean-square error need not coincide with the conditional error quantile relevant to local coverage, and Section~\ref{sec:stability} studies how this discrepancy affects coverage variation.


For trajectory $i$, define the standardized errors
\begin{align*}
    S_{ij}^{(k)}=S_k(X_i,Z_{ij},Y_{ij})=|Y_{ij}-\widehat\mu(X_i,Z_{ij})|/\widehat s_k(X_i,Z_{ij}).
\end{align*}
For any threshold function $q$, applying the trajectory-level loss from Section~\ref{sec:problem-setting} to \eqref{eq:prediction-set} gives
\begin{align}
    \notag L_{i,k}(q)=\frac{1}{M_i}\sum_{j=1}^{M_i}\mathbf 1\left\{S_{ij}^{(k)}>q(X_i)\right\}.
\end{align}
The same definition for the target trajectory gives
$L_{n+1,k}(q)=L_{n+1}(\widehat C_{k,q})$.
Each trajectory contributes one loss in $[0,1]$, irrespective of its query count. 

\subsection{Shared and Input-Dependent Thresholds}
\label{sec:constant-crc}

We first consider a scalar threshold shared across physical inputs. For $r\in\overline{\mathbb R}_+=[0,\infty]$, let $q_r(x)\equiv r$ and write
\begin{align*}
    \widehat C_{k,r}=\widehat C_{k,q_r},\qquad L_{i,k}(r)=L_{i,k}(q_r).
\end{align*}
The loss $L_{i,k}(r)$ takes values in $[0,1]$, is nonincreasing and right-continuous in $r$, and satisfies $L_{i,k}(\infty)=0$. Under Assumption~\ref{ass:exchangeability-fixed}, 
the bounded-loss conformal risk control result of \citet{angelopoulos2024conformal} therefore applies.

For each $k\in\{0,1\}$, define
\begin{align}
    \widehat q_k^{\mathrm{CRC}}=\inf\left\{r\in\overline{\mathbb R}_+:\frac{1+\sum_{i=1}^nL_{i,k}(r)}{n+1}\leq\alpha\right\},\label{eq:crc-threshold}
\end{align}
with $\inf\varnothing=\infty$. The corresponding prediction interval is
\begin{align*}
\widehat C_k^{\mathrm{CRC}}(x,z)=\widehat C_{k,\widehat q_k^{\mathrm{CRC}}}(x,z).
\end{align*}

\begin{proposition}[Trajectory Risk with a Shared Threshold]
\label{prop:constant-trajectory-crc}
Under Assumption~\ref{ass:exchangeability-fixed}, for any
$k\in\{0,1\}$, 
\begin{align*}
\mathbb E\left\{L_{n+1}\left(\widehat C_k^{\mathrm{CRC}}\right)\right\}\leq\alpha.
\end{align*}
\end{proposition}

Thus, the shared-threshold procedure controls expected trajectory-level miscoverage. Its validity requires neither independence among responses within a trajectory nor correct specification of the scale model.


A shared threshold controls marginal trajectory risk, but the conditional trajectory risk may still vary across physical inputs. We therefore allow the threshold function $q$ to belong to a prescribed class $\mathcal Q$ and estimate it using automatically adaptive conformal risk control (AA-CRC) \citep{blot2025automatically}. For each input $X_i$, the value $q(X_i)$ remains shared across all queried locations in trajectory $i$.

For a scalar $r$, define the integrated centered loss
\begin{align}
    I_{i,k}(r)=\int_0^r\{L_{i,k}(u)-\alpha\}\,du.
    \label{eq:integrated-loss}
\end{align}
For a candidate response trajectory $\boldsymbol y=(y_1,\ldots,y_{M_{n+1}})\in\mathcal Y^{M_{n+1}}$, let $L_{n+1,k}^{\boldsymbol y}(r)$ denote the target loss obtained by replacing the unobserved responses with $\boldsymbol y$, and define
$I_{n+1,k}^{\boldsymbol y}(r)=\int_0^r\{L_{n+1,k}^{\boldsymbol y}(u)-\alpha\}du$.
The candidate-dependent AA-CRC solution is
\begin{align}
    \notag \widehat q_k(\,\cdot\,;\boldsymbol y)& \in\arg\max_{q\in\mathcal Q}\Bigg\{\frac{1}{n+1}\sum_{i=1}^nI_{i,k}\{q(X_i)\} \\
    & \qquad +\frac{1}{n+1}I_{n+1,k}^{\boldsymbol y}\{q(X_{n+1})\}+\mathcal R(q)\Bigg\},\label{eq:aacrc-objective}
\end{align}
where $\mathcal R$ is a differentiable regularization term, typically the negative of a penalty. Following \citet{blot2025automatically}, define
\begin{align}
    \notag \widehat q_k^{\mathrm{AA}}(x)&=\sup_{\boldsymbol y\in\mathcal Y^{M_{n+1}}}\widehat q_k(x;\boldsymbol y) \text{~~and}
    \\
    \notag \widehat C_k^{\mathrm{AA}}(x,z)&=\widehat C_{k,\widehat q_k^{\mathrm{AA}}}(x,z).
\end{align}
The supremum is taken pointwise in $x$. When $\boldsymbol y$ equals the realized target response trajectory, the objective in \eqref{eq:aacrc-objective} treats all $n+1$ trajectories symmetrically. 

\begin{theorem}[Weighted Risk for Input-Dependent Thresholds]
\label{thm:aacrc-trajectory-risk}
Under Assumption~\ref{ass:exchangeability-fixed}, fix $k\in\{0,1\}$ and let
$\boldsymbol Y_{n+1}=(Y_{n+1,1},\ldots,Y_{n+1,M_{n+1}})$. Write $\widehat L_{n+1,k}=L_{n+1}(\widehat C_k^{\mathrm{AA}})$.
Suppose that $\mathcal Q$ is a vector space and that the AA-CRC regularity conditions in Appendix~A of the technical supplement hold. Then, for every nonnegative $h\in\mathcal Q$ satisfying $0<\mathbb E\{h(X_{n+1})\}<\infty$,
\begin{align*}
    & \mathbb E\!\left[h(X_{n+1})\bigl(\widehat L_{n+1,k}-\alpha\bigr)\right] \\
    \leq & -\mathbb E\!\left[\left.\frac{d}{d\epsilon}\mathcal R\!\left(\widehat q_k(\cdot;\boldsymbol Y_{n+1})+\epsilon h\right)\right|_{\epsilon=0}\right].
\end{align*}
\end{theorem}
The theorem controls weighted trajectory risk over the nonnegative functions in $\mathcal Q$. The regularizer $\mathcal R$ may be used to favor simpler or more stable threshold functions, with its directional derivative determining the adjustment in the bound. When $\mathcal R\equiv0$, $\mathbb E\left\{h(X_{n+1})\widehat L_{n+1,k}\right\}\leq\alpha\,\mathbb E\{h(X_{n+1})\}$.
Equivalently, the trajectory risk is at most $\alpha$ under the input distribution reweighted by $h(X)/\mathbb E\{h(X)\}$. If $1\in\mathcal Q$, taking $h\equiv1$ recovers the marginal target in \eqref{eq:trajectory-risk-target}. If $\mathcal Q$ contains all bounded measurable functions, the unregularized result further implies input-conditional trajectory-risk control almost surely.

For computation, we use the efficient AA-CRC implementation of \citet{blot2025automatically}, which replaces the candidate-dependent target term in \eqref{eq:aacrc-objective} by a conservative upper bound. The function classes and implementation details are given in Appendix~C of the technical supplement.
Figure~C.1 in the technical supplement summarizes the workflow.

\section{Analysis of Local Coverage Variation}
\label{sec:stability}



We study how the choice of scale affects local coverage variation and when incorporating physics residuals reduces that variation. To isolate the role of the scale, we treat the fitted predictor $\widehat\mu$ as fixed and compare two strictly positive population scales: the location-only scale $s_0(z)$ and the physics-informed scale $s_1(x,z)$. We write $s_0(x,z)\equiv s_0(z)$.

For each $k\in\{0,1\}$, let $q_k^\circ(x)>0$ be a population threshold such that
\begin{align*}
    C_k^\circ(x,z)
    &= \bigl[\widehat\mu(x,z)-q_k^\circ(x)s_k(x,z),\\
    &\qquad \widehat\mu(x,z)+q_k^\circ(x)s_k(x,z)\bigr]
\end{align*}
satisfies $r_{C_k^\circ}(x)=\alpha$ for almost every $x$. Define the corresponding local coverage probability by $p_k(x,z)=\mathbb P\{Y\in C_k^\circ(x,z)\mid X=x,Z=z\}$. We measure the variation by
\begin{align*}
    \mathcal V_k=\operatorname{Var}\{p_k(X,Z)\}.
\end{align*}
Because $\mathbb E\{p_k(X,Z)\mid X\}=1-\alpha$, we also have $\mathcal V_k=\mathbb E\left[\operatorname{Var}\{p_k(X,Z)\mid X\}\right]$.
Thus, $\mathcal V_k$ measures coverage variation across queried locations after each scale has been calibrated to the same conditional trajectory risk.

Let $F_{x,z}(t)=\mathbb P\{|Y-\widehat\mu(x,z)|\leq t\mid X=x,Z=z\}$, 
and let $Q_x(z)$ be its $(1-\alpha)$-quantile. Denote the corresponding conditional density by $f_{x,z}$ and define
$$ W_k(x,z)=\log\!\left\{\frac{Q_x(z)}{s_k(x,z)}\right\}, a_x(z) = Q_x(z)f_{x,z}\{Q_x(z)\},$$
and
$$\widetilde W_k(x,z)=W_k(x,z)-\frac{\mathbb E\{a_X(Z)W_k(X,Z)\mid X=x\}}{\mathbb E\{a_X(Z)\mid X=x\}}. $$
Here, $W_k$ measures the log-scale discrepancy between the scale and the conditional error quantile, while $a_x(z)$ measures the local sensitivity of coverage to a change in interval width. The centering in $\widetilde W_k$ removes the input-specific component that can be absorbed by $q_k^\circ(x)$.

Assumption~4 in Appendix~B of the technical supplement requires, for $k\in\{0,1\}$, $\left|\log\left\{q_k^\circ(X)s_k(X,Z)/Q_X(Z)\right\}\right|\leq\eta$ almost surely, together with the regularity conditions involving $L$, $a_{\min}$, and $a_{\max}$ stated there.

\begin{theorem}[Local Coverage Variation]
\label{thm:local-coverage-stability}
Suppose Assumptions~2--4 in Appendix~B of the technical supplement hold. Then $\mathcal V_0-\mathcal V_1=\Delta_{\mathrm{main}}+\varepsilon_{\mathrm{rem}}$,
where $$\Delta_{\mathrm{main}}
=\mathbb E\left[a_X(Z)^2\left\{\widetilde W_0(X,Z)^2-\widetilde W_1(X,Z)^2\right\}\right].$$
Let $K=L\left(1+a_{\max}/2a_{\min}\right)$.
Then
\begin{align*}
    |\varepsilon_{\mathrm{rem}}|\leq4a_{\max}K\eta^3+\left(2K^2+2a_{\max}KL/a_{\min}\right)\eta^4.
\end{align*}
The exact expression for $\varepsilon_{\mathrm{rem}}$ is given in Appendix~B of the technical supplement.
\end{theorem}

The leading term compares the sensitivity-weighted within-input variation of the scale--quantile discrepancy under the two scales. In particular, if $s_k(x,z)=b_k(x)Q_x(z)$ for some $b_k(x)>0$, then $W_k(x,z)=-\log b_k(x)$ does not vary with $z$, and hence $\widetilde W_k(x,z)=0$. More generally, the physics-informed scale has the smaller leading variation term when its centered discrepancy with the conditional error quantile is smaller than that of the location-only scale. With $L$, $a_{\min}$, and $a_{\max}$ fixed, the remainder is $O(\eta^3)$; consequently, $\Delta_{\mathrm{main}}>|\varepsilon_{\mathrm{rem}}|$ is sufficient for $\mathcal V_1<\mathcal V_0$.


\section{Experiments}
\label{sec:experiments}

We evaluate the empirical performance of the proposed methods on two simulated PDEs and two real data sets. Each experiment compares location-only and physics-informed scales under both CRC and AA-CRC.

All four methods within an experiment use the same trained predictor. DeepONet \citep{lu2021learning} is used for Burgers and wave. The predictors are trained from sparse responses with experiment-specific physics penalties. All methods use $\alpha=0.1$, corresponding to nominal trajectory coverage $1-\alpha=0.90$. We use $m$ for the nominal query count, while the realized query count may vary across trajectories.

We report mean trajectory coverage, mean interval length, and trajectory coverage variance. For the simulations, we also report weighted group undercoverage, defined as the weighted positive shortfall of groupwise coverage below $1-\alpha$ over prespecified input groups. Burgers and wave results are averaged over 100 repetitions. For each real data set, results are averaged over 100 random splits shared by all methods. Appendix~C of the technical supplement provides further simulation details.

\subsection{Burgers Equation}
\label{sec:burgers}

We consider the one-dimensional viscous Burgers equation \citep{burgers1948mathematical},
\begin{align*}
    \partial_t u_X(t,r)+u_X(t,r)\partial_r u_X(t,r)=\nu\,\partial_{rr}u_X(t,r),
\end{align*}
with viscosity $\nu=0.05$. We impose homogeneous Dirichlet boundary conditions and use three-mode Gaussian initial conditions parameterized by $A=(A_1,A_2,A_3)$, together with heteroscedastic observation noise. The realized query count depends on both the nominal query count $m$ and the physical input $X$. The physics-informed scale augments $(t,r)$ with log-transformed PDE, initial-condition, and boundary residuals computed from the fitted predictor. For AA-CRC, the input-dependent threshold is represented by a Gaussian RBF expansion in $A$. Further details on the data-generating process, query mechanism, model fitting, and implementation are given in Appendix~C of the technical supplement.

\begin{table}[t]
\centering

\begingroup
\fontsize{9}{10}\selectfont
\setlength{\tabcolsep}{1.2pt}
\renewcommand{\arraystretch}{1.00}

\setlength{\aboverulesep}{0.15ex}
\setlength{\belowrulesep}{0.25ex}
\setlength{\abovetopsep}{0pt}
\setlength{\belowbottomsep}{0pt}

\begin{tabular*}{\columnwidth}{
  @{\extracolsep{\fill}}
  lcccc
  @{}
}
\toprule
Method
& \shortstack[c]{Mean traj.\\cov.}
& \shortstack[c]{Mean\\len.}
& \shortstack[c]{Traj.\\var.}
& \shortstack[c]{Group\\undercov.}
\\
\midrule

\multicolumn{5}{@{}l}{\textbf{Burgers}}\\
Location-only CRC
& 0.900 & 0.0684 & 0.01008 & 0.02222 \\
Physics-informed CRC
& 0.901 & 0.0636 & 0.00349 & 0.01269 \\
Location-only AA-CRC
& 0.907 & 0.0678 & 0.00421 & 0.00737 \\
Physics-informed AA-CRC
& 0.907 & 0.0646 & 0.00229 & 0.00357 \\

\addlinespace[0.25em]

\multicolumn{5}{@{}l}{\textbf{Wave}}\\
Location-only CRC
& 0.900 & 0.1397 & 0.02480 & 0.02876 \\
Physics-informed CRC
& 0.901 & 0.1171 & 0.00277 & 0.01068 \\
Location-only AA-CRC
& 0.907 & 0.1341 & 0.01442 & 0.02155 \\
Physics-informed AA-CRC
& 0.908 & 0.1184 & 0.00230 & 0.00503 \\

\bottomrule
\end{tabular*}
\endgroup

\caption{Simulation results for the Burgers and Wave experiments
at nominal trajectory coverage \(1-\alpha=0.90\), averaged over
100 repetitions. Group undercoverage is the weighted positive
coverage shortfall over the prespecified input partition.}
\label{tab:simulation-main}
\end{table}
Table~\ref{tab:simulation-main} shows that both physics-informed scaling and input-dependent calibration reduce coverage variation. Holding the calibration rule fixed, adding physics residuals lowers trajectory coverage variance and group undercoverage under both CRC and AA-CRC. Under CRC, the variance decreases from $0.01008$ to $0.00349$ and group undercoverage from $0.02222$ to $0.01269$; under AA-CRC, the corresponding reductions are from $0.00421$ to $0.00229$ and from $0.00737$ to $0.00357$. Holding the scale fixed, AA-CRC provides a further reduction in both measures. In Appendix~D.3 of the technical supplement, we further evaluate the
leading term in Theorem~\ref{thm:local-coverage-stability}.

\begin{figure*}[t]
    \centering
    \includegraphics[width=0.9\textwidth]{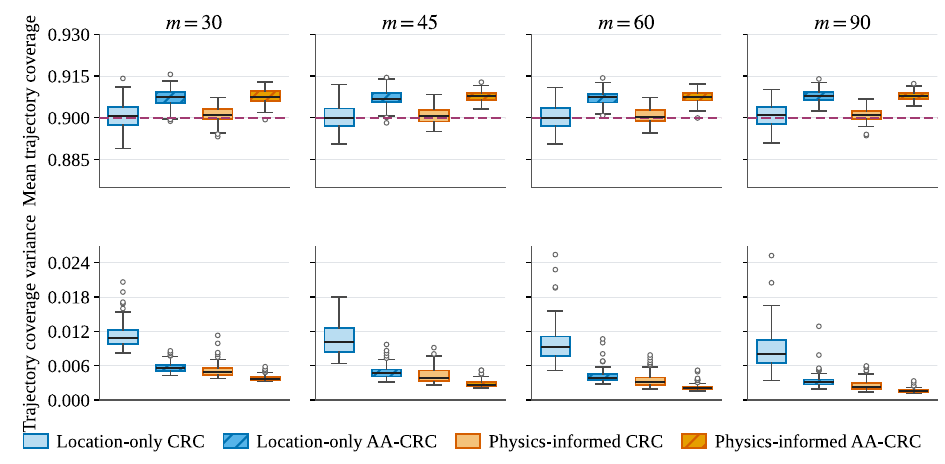}
    \caption{Sensitivity to the query-count $m$ over 100 repetitions for Burgers simulation. Across $m\in\{30,45,60,90\}$, the boxplots summarize mean trajectory coverage (top) and trajectory coverage variance (bottom). 
    }
    \label{fig:burgers-m-query}
\end{figure*}

Figure~\ref{fig:burgers-m-query} examines sensitivity to the nominal query count $m$. Across the considered values, mean trajectory coverage remains near the nominal level, while the physics-informed scale yields lower trajectory coverage variance under both CRC and AA-CRC. Additional sensitivity experiments on input variability and query count are reported in Appendix~D of the technical supplement.

\begin{figure}[t]
    \centering
    \includegraphics[width=\columnwidth]
    {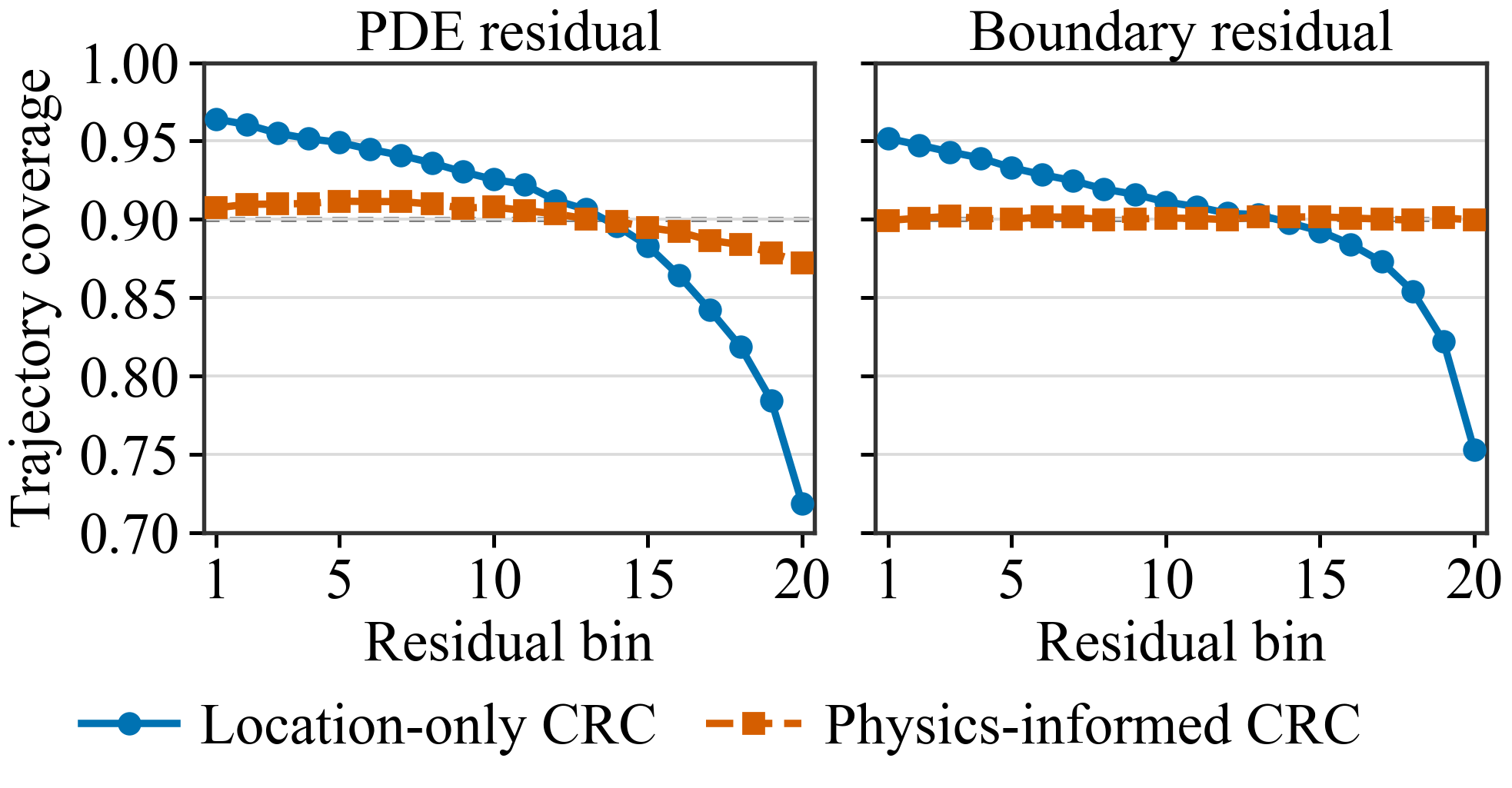}
    \caption{Trajectory coverage across PDE- and boundary-residual bins under the CRC calibration in the Burgers experiment. The dashed line marks $1-\alpha=0.90$.}
    \label{fig:burgers-residual-coverage}
\end{figure}

Figure~\ref{fig:burgers-residual-coverage} compares the two scales under the same CRC calibration rule. The location-only scale exhibits substantial undercoverage in several high PDE- and boundary-residual bins, whereas the physics-informed scale remains closer to the nominal level. 

\subsection{Wave Equation}

We consider the one-dimensional wave equation \citep{evans2010partial},
\begin{equation}
    \notag \partial_{tt}u_X(t,r)=c^2\partial_{rr}u_X(t,r).
\end{equation}
The three-mode initial-displacement family, boundary conditions, input-dependent query mechanism, and AA-CRC parameterization follow those used in the Burgers experiment. The initial velocity is zero, and the responses contain input- and location-dependent noise. The physics-informed scale augments $(t,r)$ with log-transformed PDE, initial-displacement, initial-velocity, and boundary residuals computed from the fitted predictor. Further details are given in Appendix~C of the technical supplement.

Table~\ref{tab:simulation-main} shows substantial improvements from physics-informed scaling under both calibration rules. Under CRC, trajectory coverage variance decreases by $89\%$, from $0.02480$ to $0.00277$, while mean interval length decreases by $16\%$, from $0.1397$ to $0.1171$. Under AA-CRC, trajectory coverage variance decreases from $0.01442$ to $0.00230$ and group undercoverage from $0.02155$ to $0.00503$. Mean trajectory coverage remains near the nominal level throughout.

Figure~\ref{fig:wave-residual-coverage} compares the two scales under the same CRC rule. The location-only scale exhibits substantial undercoverage in several high-residual groups, whereas the physics-informed scale yields more stable coverage across PDE- and boundary-residual groups. The improvements persist across the considered levels of input variability and query count. Appendix~D.2 of the technical supplement examines the association between the four physics residuals and prediction-error magnitude, and Appendix~D reports the full sensitivity results.

\subsection{GFRP Thermography}

We use 100 steady-state thermograms of a glass-fiber-reinforced polymer
(GFRP) plate \citep{lecompagnon2025gfrp}. Each heating configuration
defines a trajectory of front-surface temperatures sampled without
replacement from the projected heating window. We draw the query count from a Poisson distribution with mean $240$,
clip it to $[120,480]$, and cap it at the number of available pixels. Each split uses $20$, $30$, $40$, and $10$
trajectories for predictor fitting, scale fitting, calibration, and testing.

The nominal model uses steady anisotropic conduction and approximates
heating by a rear-face flux \citep{albuquerque2026thermography}. The
interior equation and the front and rear face conditions are
\begin{align*}
    \nabla\cdot(K\nabla T_X)&=0,\\
    -\boldsymbol{n}^{\top}K\nabla T_X
        &=q_{\mathrm{loss}}(T_X)-q_{\mathrm{in},X},
\end{align*}
where $K$ is the conductivity tensor, $q_{\mathrm{loss}}$ accounts for
convection and radiation, and $q_{\mathrm{in},X}$ is zero on the front
face. From the fitted 3D temperature field, the physics-informed scale
uses the normalized conduction residuals at three depths, their RMS,
and both face-flux residuals, using $\log(1+\cdot)$ of their magnitudes.

Physics-informed scaling reduces trajectory coverage variance by
$27.6\%$ under CRC and $26.4\%$ under AA-CRC, and mean interval length
by about $3$--$4\%$ (Table~\ref{tab:real-data-main}). All four mean
trajectory coverages exceed $0.90$.

\begin{table}[t]
\centering

\begingroup
\fontsize{9}{10}\selectfont
\setlength{\tabcolsep}{1.5pt}
\renewcommand{\arraystretch}{1.00}

\setlength{\aboverulesep}{0.15ex}
\setlength{\belowrulesep}{0.25ex}
\setlength{\abovetopsep}{0pt}
\setlength{\belowbottomsep}{0pt}

\begin{tabular*}{\columnwidth}{
  @{\extracolsep{\fill}}
  lccc
  @{}
}
\toprule
Method
& Mean cov.
& Mean len.
& Cov. var.
\\
\midrule

\multicolumn{4}{@{}l}{\textbf{GFRP thermography}}\\
Location-only CRC
& 0.919 & 5.16 & 0.02760 \\
Physics-informed CRC
& 0.921 & 4.96 & 0.01999 \\
Location-only AA-CRC
& 0.937 & 5.61 & 0.01917 \\
Physics-informed AA-CRC
& 0.939 & 5.42 & 0.01410 \\

\addlinespace[0.25em]

\multicolumn{4}{@{}l}{\textbf{Fresnel 3D}}\\
Location-only CRC
& 0.905 & 0.05351 & 0.01843 \\
Physics-informed CRC
& 0.902 & 0.04600 & 0.01452 \\
Location-only AA-CRC
& 0.908 & 0.05478 & 0.01797 \\
Physics-informed AA-CRC
& 0.906 & 0.04647 & 0.01398 \\

\bottomrule
\end{tabular*}
\endgroup

\caption{Real-data results at nominal trajectory coverage
\(1-\alpha=0.90\), averaged over 100 random splits.}
\label{tab:real-data-main}
\end{table}

\subsection{Fresnel 3D Electromagnetic Scattering}

We use co-polarized scattered-field measurements for the dielectric
cylinder in the third Fresnel database \citep{geffrin2009continuing}. Each
trajectory contains complex receiver measurements for one illumination
direction and one of nine frequencies from $3$ to $5$~GHz. After excluding
five directions used to check the nominal model, each split uses $100$,
$300$, $200$, and $84$ trajectories for predictor fitting, scale fitting,
calibration, and testing, respectively.

For the nominal nonmagnetic cylinder, the total electric field
$\mathbf E_X$ satisfies the frequency-domain Maxwell equation
\begin{equation*}
    \nabla\times(\nabla\times\mathbf E_X)
    - k_0^2\varepsilon_r(\boldsymbol r)\mathbf E_X
    = \mathbf{0},
\end{equation*}
where $k_0=2\pi f/c_0$ is the free-space wavenumber and
$\varepsilon_r$ is the relative permittivity. The scattered field
$\mathbf E_X-\mathbf E_X^{\mathrm{inc}}$ satisfies the outgoing
radiation condition. We use a coupled-dipole discretization
\citep{chaumet2009reconstruction} to evaluate the fitted field's internal
residual and propagate that residual to receiver $z$, yielding $P_X(z)$.

Both scales use receiver angle, frequency, and a real or imaginary
component indicator. The physics-informed scale adds the internal
residual RMS, the magnitude of the corresponding component of $P_X(z)$,
or both, after a $\log(1+\cdot)$ transform. We select the residual features using only the scale-fitting split.
A receiver is covered when both components lie in their prediction
intervals. We report the mean of the two interval lengths.

Physics-informed scaling reduces trajectory coverage variance by
$21.2\%$ under CRC and $22.2\%$ under AA-CRC. The corresponding reductions
in mean length are $14.0\%$ and $15.2\%$
(Table~\ref{tab:real-data-main}). All four mean trajectory coverages
exceed $0.90$.

\section{Conclusion}

We develop trajectory-level prediction intervals for neural operators queried at sparse, input-dependent locations to control expected average miscoverage. Incorporating physics residuals into the scale captures error-magnitude variation beyond location, while calibration sets shared or input-dependent thresholds. Under exchangeability, we prove finite-sample risk control for shared thresholds and weighted risk bounds for input-dependent ones, and characterize when physics-informed scaling stabilizes local coverage. Experiments confirm near-nominal coverage and lower variation when residuals are informative. Guarantees apply to queried-location average miscoverage under the same joint mechanism; dependent trajectories, shift, and misspecified physics remain future work.

\FloatBarrier

\section*{Acknowledgments}
Liuhua Peng is supported by the Australian Research Council
(Grant No.~LP240100101).
Changliang Zou is supported by the National Key R\&D Program of China
(Grant No.~2022YFA1003800) and the National Natural Science Foundation
of China (Grant Nos.~12231011 and 12531011).

\bibliography{ref,real_data_refs}

@misc{lecompagnon2025gfrp,
  author       = {Lecompagnon, Julien and Sarhadi, Ali and Albuquerque, Rodrigo and Eder, Martin Alexander},
  title        = {Thermographic Reference Dataset: Experimentally Simulated Gaussian-Shaped Internal Defects in {GFRP}},
  year         = {2025},
  howpublished = {Zenodo},
  doi          = {10.5281/zenodo.17378682},
  note         = {DOI: 10.5281/zenodo.17378682}
}

@article{albuquerque2026thermography,
  author  = {Albuquerque, Rodrigo Q. and Lecompagnon, Julien and Sarhadi, Ali and Ruckd{\"a}schel, Holger and Eder, Martin A.},
  title   = {Advancing {IR} Laser Thermography in Composites via Thermal Analysis-Informed Machine Learning},
  journal = {ACS Applied Materials \& Interfaces},
  year    = {2026},
  volume  = {18},
  number  = {16},
  pages   = {23751--23761},
  doi     = {10.1021/acsami.6c00835}
}

@article{geffrin2009continuing,
  author  = {Geffrin, J. M. and Sabouroux, P.},
  title   = {Continuing with the {Fresnel} Database: Experimental Setup and Improvements in {3D} Scattering Measurements},
  journal = {Inverse Problems},
  year    = {2009},
  volume  = {25},
  number  = {2},
  pages   = {024001},
  doi     = {10.1088/0266-5611/25/2/024001}
}

@article{chaumet2009reconstruction,
  author  = {Chaumet, Patrick C. and Belkebir, Kamal},
  title   = {Three-Dimensional Reconstruction from Real Data Using a Conjugate Gradient-Coupled Dipole Method},
  journal = {Inverse Problems},
  year    = {2009},
  volume  = {25},
  number  = {2},
  pages   = {024003},
  doi     = {10.1088/0266-5611/25/2/024003}
}

@book{evans2010partial,
  author    = {Evans, Lawrence C.},
  title     = {Partial Differential Equations},
  edition   = {2nd},
  series    = {Graduate Studies in Mathematics},
  volume    = {19},
  publisher = {American Mathematical Society},
  address   = {Providence, RI},
  year      = {2010},
  doi       = {10.1090/gsm/019}
}

@incollection{burgers1948mathematical,
  author    = {Burgers, J. M.},
  title     = {A Mathematical Model Illustrating the Theory of Turbulence},
  booktitle = {Advances in Applied Mechanics},
  volume    = {1},
  pages     = {171--199},
  publisher = {Academic Press},
  address   = {New York},
  year      = {1948},
  doi       = {10.1016/S0065-2156(08)70100-5}
}

@article{harris2025locally,
  title   = {Locally Adaptive Conformal Inference for Operator Models},
  author  = {Harris, Trevor and Liu, Yan},
  journal = {arXiv preprint arXiv:2507.20975},
  year    = {2025},
  doi     = {10.48550/arXiv.2507.20975}
}

@article{lee2023hierarchical,
  author  = {Lee, Yonghoon and Foygel Barber, Rina and Willett, Rebecca},
  title   = {Distribution-Free Inference with Hierarchical Data},
  journal = {ACM/IMS Journal of Data Science},
  year    = {2026},
  doi     = {10.1145/3786352}
}

@article{wang2026registration,
  author  = {Wang, Fangyi and Kurtek, Sebastian and Zhang, Yuan},
  title   = {Joint Registration and Conformal Prediction for Partially
             Observed Functional Data},
  journal = {Journal of Computational and Graphical Statistics},
  year    = {2026},
  doi     = {10.1080/10618600.2026.2634823},
  note    = {Published online 14 April 2026}
}

@article{diquigiovanni2025importance,
  author  = {Diquigiovanni, Jacopo and Fontana, Matteo and Vantini, Simone},
  title   = {The Importance of Being a Band: Finite-Sample Exact
             Distribution-Free Prediction Sets for Functional Data},
  journal = {Statistica Sinica},
  year    = {2025},
  volume  = {35},
  number  = {2},
  pages   = {853--871},
  doi     = {10.5705/ss.202022.0087}
}

@inproceedings{podina2024conformalized,
  title        = {Conformalized Physics-Informed Neural Networks},
  author       = {Podina, Lena and Torabi Rad, Mahdi and Kohandel, Mohammad},
  booktitle    = {ICLR 2024 Workshop on AI for Differential Equations in Science},
  year         = {2024},
  eprint       = {2405.08111},
  archivePrefix= {arXiv},
  primaryClass = {cs.LG},
  doi          = {10.48550/arXiv.2405.08111}
}

@article{garg2022variational,
  title   = {{VB-DeepONet}: A {Bayesian} operator learning framework for uncertainty quantification},
  author  = {Garg, Shailesh and Chakraborty, Souvik},
  journal = {Engineering Applications of Artificial Intelligence},
  volume  = {118},
  pages   = {105685},
  year    = {2023},
  doi     = {10.1016/j.engappai.2022.105685}
}

@inproceedings{angelopoulos2024conformal,
  title     = {Conformal Risk Control},
  author    = {Angelopoulos, Anastasios N. and Bates, Stephen and Fisch, Adam and Lei, Lihua and Schuster, Tal},
  booktitle = {International Conference on Learning Representations},
  year      = {2024},
  url       = {https://openreview.net/forum?id=33XGfHLtZg}
}

@inproceedings{blot2025automatically,
  title     = {Automatically Adaptive Conformal Risk Control},
  author    = {Blot, Vincent and Angelopoulos, Anastasios Nikolas and Jordan, Michael and Brunel, Nicolas J.-B.},
  booktitle = {Proceedings of The 28th International Conference on Artificial Intelligence and Statistics},
  pages     = {19--27},
  year      = {2025},
  editor    = {Li, Yingzhen and Mandt, Stephan and Agrawal, Shipra and Khan, Emtiyaz},
  volume    = {258},
  series    = {Proceedings of Machine Learning Research},
  publisher = {PMLR},
  url       = {https://proceedings.mlr.press/v258/blot25a.html}
}

@article{yang2022scalable,
  title   = {Scalable Uncertainty Quantification for Deep Operator
             Networks Using Randomized Priors},
  author  = {Yang, Yibo and Kissas, Georgios and Perdikaris, Paris},
  journal = {Computer Methods in Applied Mechanics and Engineering},
  volume  = {399},
  pages   = {115399},
  year    = {2022},
  doi     = {10.1016/j.cma.2022.115399}
}

@article{garg2023randomized,
  title   = {Randomized prior wavelet neural operator for uncertainty quantification},
  author  = {Garg, Shailesh and Chakraborty, Souvik},
  journal = {Probabilistic Engineering Mechanics},
  volume  = {81},
  pages   = {103817},
  year    = {2025},
  doi     = {10.1016/j.probengmech.2025.103817}
}

@article{magnani2022approximate,
  title   = {Approximate {Bayesian} Neural Operators: Uncertainty Quantification for Parametric {PDEs}},
  author  = {Magnani, Emilia and Kr{\"a}mer, Nicholas and Eschenhagen, Runa and Rosasco, Lorenzo and Hennig, Philipp},
  journal = {Transactions on Machine Learning Research},
  year    = {2025},
  url     = {https://openreview.net/forum?id=6WvIkYsMA8}
}

@article{bulte2025probabilistic,
  title   = {Probabilistic Neural Operators for Functional Uncertainty Quantification},
  author  = {B{\"u}lte, Christopher and Scholl, Philipp and Kutyniok, Gitta},
  journal = {Transactions on Machine Learning Research},
  year    = {2025},
  url     = {https://openreview.net/forum?id=gangoPXSRw}
}

@article{lu2021learning,
  title   = {Learning nonlinear operators via {DeepONet} based on the universal approximation theorem of operators},
  author  = {Lu, Lu and Jin, Pengzhan and Pang, Guofei and Zhang, Zhongqiang and Karniadakis, George Em},
  journal = {Nature Machine Intelligence},
  volume  = {3},
  number  = {3},
  pages   = {218--229},
  year    = {2021},
  doi     = {10.1038/s42256-021-00302-5}
}

@article{wang2021learning,
  title   = {Learning the solution operator of parametric partial differential equations with physics-informed {DeepONets}},
  author  = {Wang, Sifan and Wang, Hanwen and Perdikaris, Paris},
  journal = {Science Advances},
  volume  = {7},
  number  = {40},
  pages   = {eabi8605},
  year    = {2021},
  doi     = {10.1126/sciadv.abi8605}
}

@article{li2024physics,
  title   = {Physics-Informed Neural Operator for Learning Partial Differential Equations},
  author  = {Li, Zongyi and Zheng, Hongkai and Kovachki, Nikola
             and Jin, David and Chen, Haoxuan and Liu, Burigede
             and Azizzadenesheli, Kamyar and Anandkumar, Anima},
  journal = {ACM/IMS Journal of Data Science},
  volume  = {1},
  number  = {3},
  pages   = {1--27},
  year    = {2024},
  doi     = {10.1145/3648506}
}

@article{yu2026conformal,
  title   = {A conformal prediction framework for uncertainty quantification in physics-informed neural networks},
  author  = {Yu, Yifan and Ho, Cheuk Hin and Wang, Yangshuai},
  journal = {Journal of Computational Physics},
  volume  = {561},
  pages   = {114979},
  year    = {2026},
  doi     = {10.1016/j.jcp.2026.114979},
  eprint  = {2509.13717},
  archivePrefix = {arXiv},
  primaryClass  = {cs.LG}
}

@article{moya2025conformalized,
  title   = {Conformalized-DeepONet: A distribution-free framework for uncertainty quantification in deep operator networks},
  author  = {Moya, Christian and Mollaali, Amirhossein and Zhang, Zecheng and Lu, Lu and Lin, Guang},
  journal = {Physica D: Nonlinear Phenomena},
  volume  = {471},
  pages   = {134418},
  year    = {2025},
  doi     = {10.1016/j.physd.2024.134418},
  eprint  = {2402.15406},
  archivePrefix = {arXiv},
  primaryClass  = {cs.LG}
}

@inproceedings{gopakumar2025calibrated,
  title     = {Calibrated Physics-Informed Uncertainty Quantification},
  author    = {Gopakumar, Vignesh and
               Gray, Ander and
               Zanisi, Lorenzo and
               Nunn, Timothy and
               Giles, Daniel and
               Kusner, Matt and
               Pamela, Stanislas and
               Deisenroth, Marc Peter},
  booktitle = {Proceedings of the 42nd International Conference on Machine Learning},
  series    = {Proceedings of Machine Learning Research},
  volume    = {267},
  pages     = {20103--20141},
  year      = {2025},
  publisher = {PMLR},
  url       = {https://proceedings.mlr.press/v267/gopakumar25a.html}
}

@article{ma2024calibrated,
  title   = {Calibrated Uncertainty Quantification for Operator Learning via Conformal Prediction},
  author  = {Ma, Ziqi and Pitt, David and Azizzadenesheli, Kamyar and Anandkumar, Anima},
  journal = {Transactions on Machine Learning Research},
  year    = {2024},
  url     = {https://openreview.net/forum?id=cGpegxy12T}
}

@inproceedings{li2021fourier,
  title     = {Fourier Neural Operator for Parametric Partial Differential Equations},
  author    = {Li, Zongyi and Kovachki, Nikola Borislavov and Azizzadenesheli, Kamyar and Liu, Burigede and Bhattacharya, Kaushik and Stuart, Andrew M. and Anandkumar, Anima},
  booktitle = {International Conference on Learning Representations},
  year      = {2021},
  url       = {https://openreview.net/forum?id=c8P9NQVtmnO}
}

@article{garg2025neuroscience,
  title   = {Distribution free uncertainty quantification for neuroscience-inspired deep neural operators},
  author  = {Garg, Shailesh and Chakraborty, Souvik},
  journal = {Journal of Computational Physics},
  volume  = {534},
  pages   = {114012},
  year    = {2025},
  doi     = {10.1016/j.jcp.2025.114012}
}

@article{kobayashi2025cmco,
  title   = {Distribution-Free Uncertainty-Aware Virtual Sensing via Conformalized Neural Operators},
  author  = {Kobayashi, Kazuma and Garg, Shailesh and Ahmed, Farid and Chakraborty, Souvik and Alam, Syed Bahauddin},
  journal = {arXiv preprint arXiv:2507.11574},
  year    = {2025}
}

@article{gibbs2025conformal,
  title   = {Conformal Prediction with Conditional Guarantees},
  author  = {Gibbs, Isaac and Cherian, John J. and
             Cand{\`e}s, Emmanuel J.},
  journal = {Journal of the Royal Statistical Society Series B:
             Statistical Methodology},
  volume  = {87},
  number  = {4},
  pages   = {1100--1126},
  year    = {2025},
  doi     = {10.1093/jrsssb/qkaf008}
}

\end{document}